\documentclass[letterpaper]{article}
\usepackage[preprint]{aaai2027}
\usepackage[hyphens]{url}
\usepackage{graphicx}
\usepackage{natbib}
\usepackage{caption}
\usepackage{amsmath}
\usepackage{amssymb}
\usepackage{amsthm}
\usepackage{booktabs}
\usepackage{makecell}
\usepackage{multirow}

\newtheoremstyle{blastdef}
  {6pt}
  {6pt}
  {\normalfont}
  {\parindent}
  {\scshape}
  {.}
  {0.5em}
  {\thmname{#1}\thmnumber{ #2}\thmnote{.\ \textit{#3}}}
\theoremstyle{blastdef}
\newtheorem{definition}{Definition}

\newcommand{\best}[1]{\textbf{#1}}
\newcommand{\second}[1]{\underline{#1}}

\title{ManiDF: A Manifold Distortion Field for Irregular Multivariate Time Series Forecasting}
\author{
    Weijie Zhu\textsuperscript{\rm 1,2},
    Bin Xu\textsuperscript{\rm 1},
    Zezhi Shao\textsuperscript{\rm 1},
    Chengqing Yu\textsuperscript{\rm 1},
    Yongjun Xu\textsuperscript{\rm 1,2},
    Fei Wang\textsuperscript{\rm 1,2}\corresponding
}
\affiliations{
    \textsuperscript{\rm 1}State Key Laboratory of AI Safety, Institute of Computing Technology,\\
    Chinese Academy of Sciences, Beijing, China\\
    \textsuperscript{\rm 2}University of Chinese Academy of Sciences, Beijing, China\\
    \{zhuweijie26s, xubin, shaozezhi, yuchengqing, xyj, wangfei\}@ict.ac.cn
}

\begin{document}

\maketitle

\begin{abstract}

Irregular Multivariate Time Series (IMTS) forecasting is critical yet challenging due to irregular missing patterns induced by extensive missing values. Such irregularity breaks the temporal uniformity of the manifold trajectory and distorts its underlying geometry, a phenomenon we formally define as \textit{Series-Level Manifold Distortion}. Existing approaches predominantly rely on \textit{Temporal Representation Construction} (TRC), including direct interpolation and alignment-based strategies, to force irregular observations onto a unified grid. However, our theoretical analysis proves that under large sampling gaps, finite-step TRC cannot preserve semantic consistency. To address this, we propose \textbf{ManiDF} (Manifold Distortion Field), a novel framework that shifts the paradigm from implicit masking to explicit distortion-aware restoration. Specifically, ManiDF estimates geometric disruption at two complementary granularities: \textit{Step-level Distortion} (measuring global slice integrity) and \textit{Variable-level Distortion} (capturing local channel reliability). We then design a distortion-aware mechanism that injects step-level distortion into temporal embeddings to guide manifold restoration and utilizes variable-level distortion to weight the aggregation across variables, thereby suppressing unreliable observations. Extensive experiments on real-world benchmarks demonstrate that ManiDF significantly outperforms state-of-the-art baselines, validating its effectiveness in recovering intrinsic semantics from highly distorted data. Our code is available at \url{https://github.com/ICT-Weijie/ManiDF}.

\end{abstract}

\section{Introduction}

Time series are widely used in healthcare, biomechanics, climate science, and astronomy~\cite{engleAutoregressiveConditionalDuration1998,de2019gru,rubanova2019latent,DBLP:conf/iclr/ShuklaM19,xu2026unobservable}, with applications such as wind speed forecasting~\cite{YU2027135004}. Irregular multivariate time series (IMTS) exhibit non-uniform sampling, structured missingness, and cross-variable asynchrony, making irregular multivariate time series forecasting (IMTSF)~\cite{cheRecurrentNeuralNetworks2018} difficult to model faithfully.

\begin{figure}[t]
    \centering
    \includegraphics[width=\columnwidth]{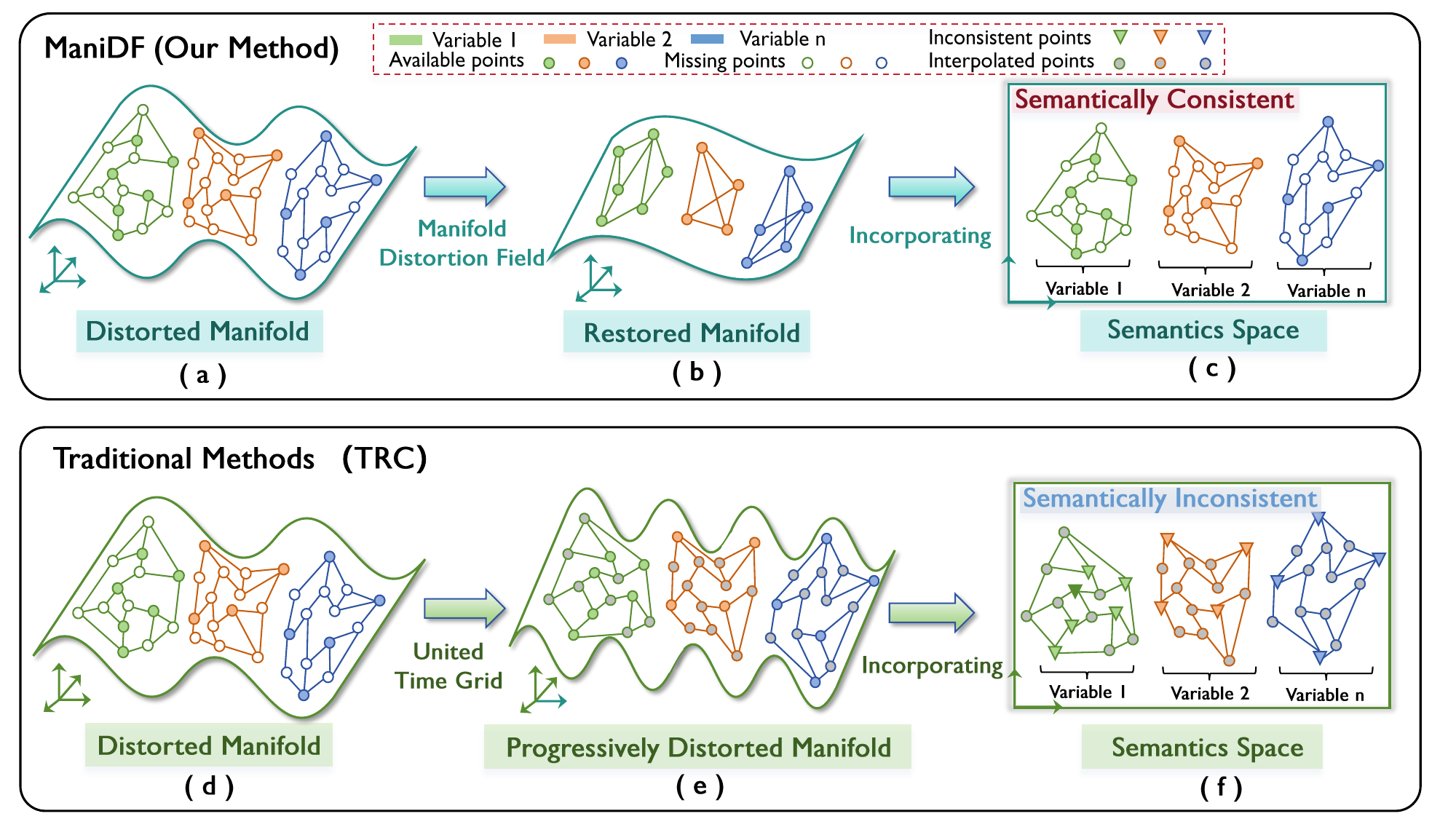}
    \caption{Comparison showing that our explicit distortion restoration preserves semantic consistency, whereas TRC distorts manifold progressively.}
    \label{fig:wide-image}
\end{figure}

To handle such irregular observations, existing methods generally resort to \textit{Temporal Representation Construction} (TRC), which first converts raw asynchronous observations into unified model-consumable representations and then performs forecasting. TRC strategies include \textit{Direct Imputation}~\cite{cheRecurrentNeuralNetworks2018, rubanova2019latent,10.5555/3540261.3541892,10.1145/3447548.3467419,10.1145/3485447.3512030,DBLP:conf/icml/SchirmerELR22,Zhou2025RevitalizingCP}, which fills missing values via zero-padding, decay, or interpolation, and \textit{Alignment-based Strategies}~\cite{pmlr-v235-zhang24bw,yalavarthi2024grafiti,liu2025timecheat,Zhou2025RevitalizingCP}, which organize asynchronous observations into unified grids, patches, or aggregated representations. However, when missing rates in real-world IMTS exceed 90\%, as in MIMIC-III~\cite{pmlr-v235-zhang24bw} and USHCN~\cite{osti_1394920}, the TRC paradigm may introduce pseudo-temporal steps and synthetic cross-variable synchronization, as illustrated in Figure~\ref{fig:wide-image}.

This leads to a natural question: \textit{Does force-fitting highly sparse IMTS onto a unified temporal representation compromise the latent semantic space?}

\begin{figure*}[t]
    \centering
    \includegraphics[width=\textwidth]{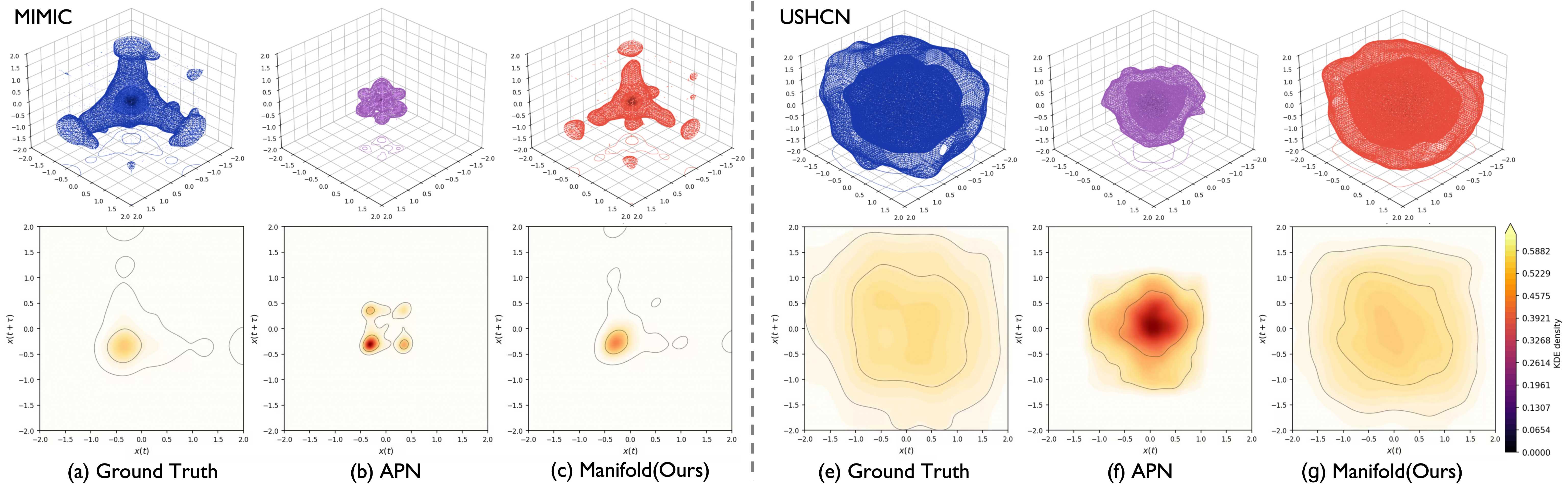}
    \caption{Manifold visualization via PSR and density distributions for Ground Truth, APN, and ManiDF on MIMIC and USHCN.}
    \label{fig:manifold}
\end{figure*}

To address this, inspired by the manifold hypothesis~\cite{bonet2025sliced, oh2025flowpath}, we view a regular time series as ideal uniform samples along a latent trajectory. In IMTS, irregular missing patterns perturb this trajectory and form what we define as \emph{Series-Level Manifold Distortion}. Figure~\ref{fig:manifold}, visualized using phase-space reconstruction (PSR)~\cite{DBLP:conf/nips/HuH00PWL24}, shows that the ground truth forms a well-spread distorted manifold, whereas APN compresses it into a dense central region, indicating manifold collapse under TRC. In contrast, ManiDF better preserves the geometric spread of the distorted manifold. Based on this, we analyze the suitability of TRC and prove that finite-step TRC incurs unavoidable distortion that grows with the maximal sampling gap under irregular sampling. Therefore, irregular missing patterns constitute informative structure rather than noise, and the resulting \emph{Series-Level Manifold Distortion} should be explicitly modeled.

Resolving this distortion confronts two fundamental dilemmas: \textbf{(1) Distortion quantification dilemma without reconstruction.} Fundamentally, this manifold distortion causes an entire disruption of the sequence's semantics. However, employing TRC would inevitably introduce artificial pseudo-temporal steps. Thus, we must capture such intrinsic deformation directly from sparse, raw observations. \textbf{(2) Learning dilemma for distortion integration.} Even if quantified, adaptively incorporating this distortion information into representation learning remains formidable. A forecaster must identify which sparse observations carry information about future values.

Motivated by these challenges, we propose \textbf{ManiDF} (\textbf{M}anifold \textbf{D}istortion \textbf{F}ield for irregular time series forecasting), which explicitly models and restores manifold distortion rather than force-aligning irregular observations via TRC. Figure~\ref{fig:wide-image} highlights this contrast: ManiDF explicitly restores distorted manifolds to preserve semantic consistency, while TRC-style construction can progressively distort manifolds and break semantic consistency.

This novel framework tackles the aforementioned dilemmas through two core designs: (1) To resolve the distortion quantification dilemma, we introduce an explicit Manifold Distortion Field. It decomposes the geometric disruption induced by irregular missing patterns into two complementary forms, \textit{step-level} and \textit{variable-level} distortions, thereby characterizing series-level semantic disruption across temporal and variable dimensions, instead of relying on TRC.
 (2) To resolve the distortion integration dilemma, we design a Distortion-Aware Representation and Aggregation Mechanism. This utilizes \textit{step-level distortion} during temporal encoding for representation restoration and \textit{variable-level distortion} during variable aggregation for weighted downsampling, adaptively regulating the contribution of distinct observations to the final semantic representation under cross-variable asynchronous conditions.

Our major contributions are summarized as follows:

\begin{itemize}

  \item We formalize \textit{Series-Level Manifold Distortion}, a new phenomenon in IMTS where irregular missing patterns affect the latent semantic space, and prove the limitations of the TRC paradigm. Accordingly, we propose a new paradigm that explicitly restores distorted semantics.

  \item We propose \textbf{ManiDF}, a novel framework that constructs a computable \textit{Manifold Distortion Field} to decompose geometric disruption into \textit{step-level} and \textit{variable-level} distortions, and leverages them in distortion-aware embedding and aggregation to restore distorted manifold semantics.

  \item We conduct extensive experiments on real-world benchmarks, showing that ManiDF consistently outperforms state-of-the-art baselines and effectively restores intrinsic semantics from complex missing patterns.
\end{itemize}

\section{Related Works}

\subsection{Irregular Multivariate Time Series Forecasting}

Universal forecasting corpora balance temporal patterns~\cite{shao2025blast,li2026quals}. Within an irregular multivariate time series, non-uniform sampling, structured missingness~\cite{yu2025merlin}, and inter-variable asynchrony make standard grid-based models difficult to apply directly. Existing approaches to IMTS forecasting fall into two broad groups.
\textbf{(i) Direct Imputation.} GRU-D \cite{cheRecurrentNeuralNetworks2018} imputes missing values by decaying the last observation toward the empirical mean according to elapsed time, while other methods align asynchronous observations onto unified grids through zero-padding \cite{Zhou2025RevitalizingCP}. To model continuous temporal dynamics, Neural ODE-based approaches \cite{rubanova2019latent,10.5555/3540261.3541892,10.1145/3447548.3467419,10.1145/3485447.3512030,DBLP:conf/icml/SchirmerELR22} parameterize latent states as continuous functions of time, thereby bridging sparse observations through learned trajectories.
\textbf{(ii) Alignment Strategies.} Rather than directly imputing missing values, these methods organize irregular observations through patching or temporal aggregation. tPatchGNN \cite{pmlr-v235-zhang24bw} decomposes irregular sequences into fixed-length patches, GraFITi \cite{yalavarthi2024grafiti} and TimeCHEAT \cite{liu2025timecheat} aggregate asynchronous observations through graph-based interactions, and KAFNet \cite{Zhou2025RevitalizingCP} employs learnable temporal kernels to condense sparse zero-padded sequences. Despite their different implementations, these approaches generally construct intermediate temporal representations before forecasting.

\subsection{Temporal Representation Construction}

We refer to this shared paradigm as Temporal Representation Construction (TRC) \cite{cheRecurrentNeuralNetworks2018,rubanova2019latent,pmlr-v235-zhang24bw}, which maps sparse and asynchronous observations into intermediate temporal representations before forecasting. In video understanding, observed frames provide evidence for training~\cite{zhu2026mesd}.
In sparse IMTS, the evidence available for forecasting includes both the observed values and the gaps between observations of each variable. Imputation-based TRC can introduce pseudo-temporal artifacts by filling unobserved regions with synthetic values or trajectories, while alignment-based TRC may obscure the correspondence between asynchronous variables \cite{DBLP:conf/iclr/ShuklaM21}. In highly sparse settings such as MIMIC and USHCN, such force-fitting may distort the intrinsic temporal structure and weaken the semantic consistency of the resulting representation. Rather than further refining TRC to regularize irregularity, ManiDF characterizes irregular missing patterns as Manifold Distortion and explicitly incorporates this structural information into representation restoration, motivated by the manifold hypothesis \cite{bonet2025sliced,oh2025flowpath}.

\section{Preliminaries}
    \subsection{Representation for IMTS}

To accommodate IMTS irregular missing patterns, we adopt a series-based representation following this work~\cite{10.1145/3711896.3737171}. We model a $D$-dimensional sample as a collection of $D$ univariate Irregular Sparse Time Series (ISTS), denoted as $\mathcal{O}$:
\begin{equation}
\mathcal{O}=\{\mathbf{o}^d\}_{d=1}^{D},
\quad
\mathbf{o}^d=\{(t_i^d, x_i^d)\}_{i=1}^{L_d}.
\end{equation}
where $L_d$ is the number of valid observations for the $d$-th variable.
Each tuple $(t_i^d, x_i^d)$ represents a valid observation, preserving the raw asynchronous structure without artificial imputation.

Therefore, IMTS forecasting can be formulated as:
given historical observations $\mathcal{O}$ and a set of prediction queries $\mathcal{Q} = \{t_j^d\}_{j=1}^{|\mathcal{Q}|}$ (where $t_j^d$ denotes a future timestamp for variable $d$, $j$ prediction queries, and $t_j > t_{L_d}$)
, the goal is to predict the corresponding values $\hat{\mathcal{X}} = \{\hat{x}_j\}_{j=1}^{|\mathcal{Q}|}$. The mapping $\mathcal{F}_{\theta}$ is defined as:
\begin{equation}
    \mathcal{F}_{\theta}(\mathcal{O}, \mathcal{Q}) \longrightarrow \hat{\mathcal{X}}.
\end{equation}
The objective is to learn parameters $\theta$ that minimize the discrepancy between predictions $\hat{\mathcal{X}}$ and the ground truth $\mathcal{X}_{GT}$.

\subsection{Problem Definition}
Under the manifold hypothesis, the latent state evolves as a continuous trajectory $\gamma(t)$ on a manifold $\mathcal{M}$.

\begin{definition}
\textbf{\textit{Ideal Projection for MTS.}} For an ideal regular time series, we assume a stable observation mapping $\Phi:\mathcal{M}\to\mathbb{R}^{D}$. Each latent state $\gamma(t)$ maps to a unique \emph{ideal observation vector} $\mathbf{x}^*(t)$:
\begin{equation}
    \mathbf{x}^*(t)=\Phi(\gamma(t)).
\end{equation}
\end{definition}

\begin{definition}
\textbf{\textit{Irregular Observation under IMTS.}} In IMTS, we observe an irregular set $\mathcal{O}$. Due to asynchrony and structured missingness, the stable mapping $\Phi$ is only partially revealed. Consequently, at a unified timestamp $t_k$, the ideal projection bifurcates into an observed entry or an unobserved one:
\begin{equation}
    \Phi(\gamma(t_k)) \to
    \begin{cases}
        x_{k}^{d} & \text{if } x_{k}^{d} \text{ is observed}, \\
        \emptyset & \text{otherwise}.
    \end{cases}
\end{equation}
Let $\mathcal{T}=\{t_k\}_{k=1}^{K}$ denote the global unified timestamp set, where $x_{k}^{d}$ is a valid observation and $\emptyset$ indicates that the corresponding component of the ideal projection is unobserved. This irregular missingness distorts the effective trajectory on $\mathcal{M}$ and makes the latent-to-observation mapping harder to learn.
\end{definition}
\begin{definition}
\textit{\textbf{Distortion Rate.}} We quantify the structural degradation induced by irregular sampling by defining a distortion rate on the time$\times$variable Manifold Distortion Field:
\begin{equation}
    \delta_{k,d} \in [0, 1].
\end{equation}
where a larger $\delta_{k,d}$ estimates a higher degree of distortion, implying that the underlying semantic mapping is more difficult to capture and predict, and vice versa.
\end{definition}
\begin{definition}
\textit{\textbf{Series-level Manifold Distortion}}. Therefore, we transform the problem into explicitly characterizing the distortion rate to model the distortion-aware temporal mapping. We formulate the actual irregular observation $x_k^d$ as the ideal manifold projection modulated by a Distortion Field:
\begin{equation}
    x_k^d = \mathcal{G}\!\Big(\underbrace{h(\gamma(t_k))_d}_{\text{Ideal Projection } \tilde{\mathbf{x}}_k^d},\ \underbrace{\delta_{k,d}}_{\text{Distortion}}\Big),
\end{equation}
where $h(\gamma(t_k))_d$ denotes the ideal projection value $\tilde{\mathbf{x}}_k^d$, $\delta_{k,d}\in[0,1]$ is the distortion rate, and $\mathcal{G}(\cdot,\cdot)$ is a distortion-coupling operator instantiated by our restoration module.
\end{definition}

\section{Methodology}
\begin{figure*}[t]
    \centering
    \includegraphics[width=\textwidth]{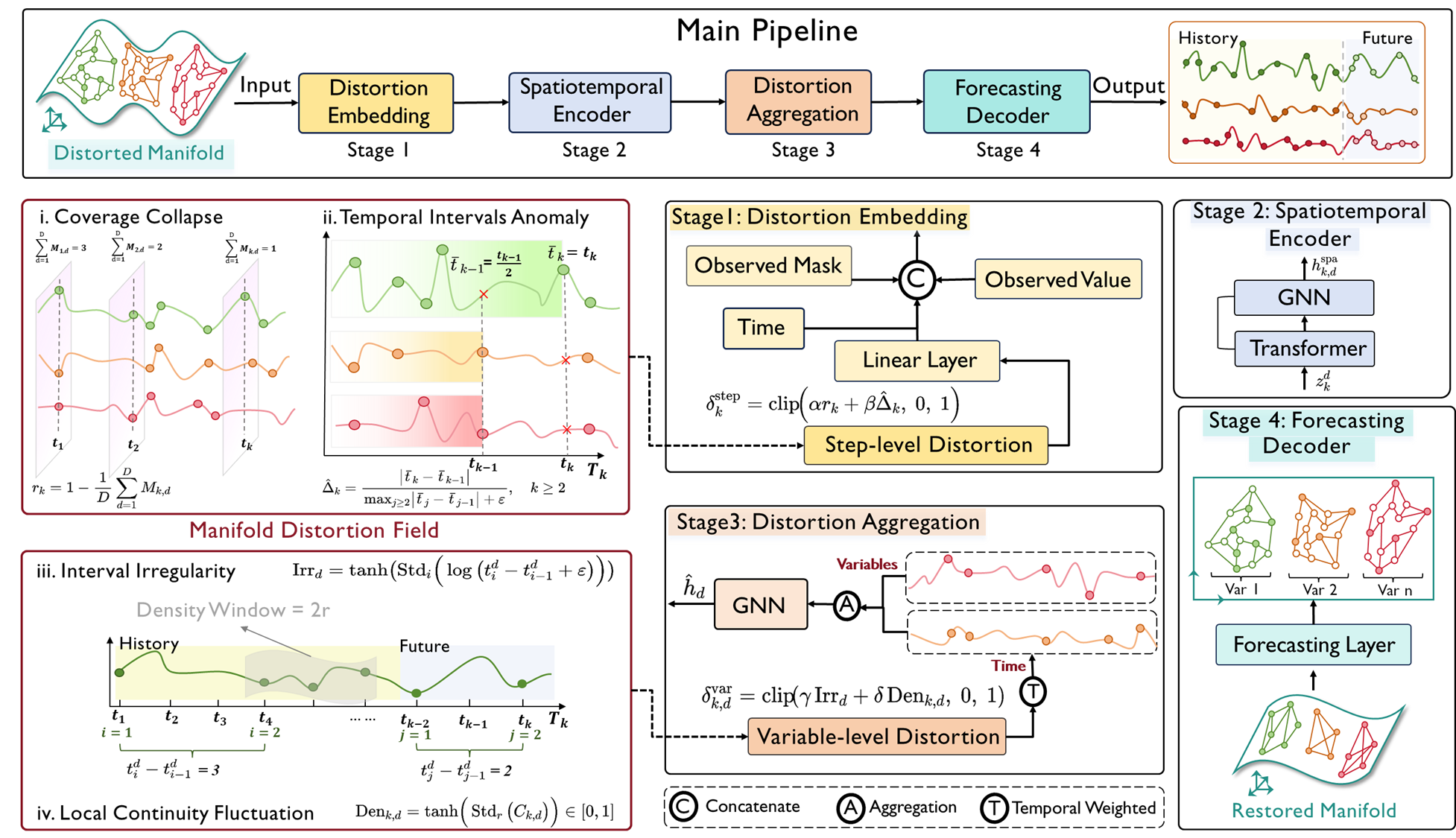}
    \caption{Framework overview of ManiDF for irregular multivariate time series forecasting. ManiDF constructs a computable distortion field from raw irregular observations and uses step-level distortion for embedding enhancement and variable-level distortion for reliability-aware aggregation before final forecasting.}
    \label{fig:pipeline}
\end{figure*}

Figure~\ref{fig:pipeline} illustrates the overall framework of ManiDF, where a computable distortion field is first estimated from raw irregular observations and then incorporated into embedding and aggregation for forecasting.

\subsection{\textbf{Theoretical Analysis}}

Under the manifold hypothesis, an ideal regular time series can be regarded as uniform observations of a continuous latent trajectory, whereas IMTS only partially reveals this trajectory through sparse and asynchronous observations. Thus, irregularity should be viewed not only as value missingness, but also as geometric distortion of the latent temporal trajectory.

Large sampling gaps allow the latent trajectory to evolve substantially between observations, while TRC compresses such continuous transitions into finite temporal representation steps. The main conclusion is summarized as follows.

\noindent\textit{\textbf{Proposition 1. Geometric Limitation of TRC under Large Sampling Gaps. }}
For IMTS with high missing rates, consider any TRC representation with bounded temporal transition capacity. Then the bi-Lipschitz distortion constant $L$ of the induced mapping is lower-bounded by
\begin{equation}
L \;\ge\; \frac{v_x}{\beta\, C_{\phi}}\,\Delta_{\max},
\end{equation}
where $\Delta_{\max}$ is the maximal sampling gap and $\frac{v_x}{\beta C_\phi}$ is a positive constant determined by the trajectory and the representation. Here $\beta$ bounds the Lipschitz constant of the observation map~\cite{DBLP:conf/icml/AnilLG19}, and $C_{\phi}$ bounds the distance between consecutive representations.

\textit{Proposition 1} indicates that the distortion of TRC representations grows with the maximal sampling gap, making finite-step temporal representations less capable of preserving the intrinsic geometry of the latent manifold. This motivates ManiDF to explicitly approximate missingness-induced distortion from raw irregular observations. Specifically, ManiDF summarizes such distortion into step-level degradation and variable-level reliability, which are then used to guide embedding and aggregation, respectively.

\subsection{Manifold Distortion Field}

We construct a computable \textit{Manifold Distortion Field} from raw irregular observations. Since the exact latent manifold geometry cannot be directly accessed, ManiDF estimates missingness-induced distortion from observable sampling patterns. Specifically, the field characterizes distortion from two complementary perspectives: \textit{Step-level Distortion}, capturing temporal-slice degradation caused by coverage loss and abnormal intervals, and \textit{Variable-level Distortion}, measuring channel-wise reliability under irregular sampling and local continuity fluctuation. The former guides embedding, while the latter regulates aggregation.

        \subsubsection{\textbf{Step-level Distortion}}

For each temporal index $k$, we define a step-level distortion metric $\delta^{\text{step}}_{k}\in[0,1]$ to quantify the degradation of the current temporal slice. It consists of two components.

\textbf{(a) Coverage Collapse ($r_k$).}

Structured missingness may cause multiple variables to be absent at the same slice, reducing the effective dimensionality of the observation. We quantify this coverage loss as
\begin{equation}
    r_k = 1 - \frac{1}{D}\sum_{d=1}^{D} M_{k,d},
\end{equation}
where $D$ is the number of variables and $M_{k,d} \in \{0,1\}$ is the visibility mask derived from the observation set $\mathcal{O}$. A higher $r_k$ implies a severe loss of spatial information, making the ideal mapping $h(\gamma(t_k))$ ill-posed.

\textbf{(b) Temporal Intervals Anomaly ($\hat{\Delta}_k$).}
Irregular sampling also distorts the temporal parameterization of the sequence. We define the effective timestamp of slice $k$ as the centroid of valid observations:
\begin{equation}
    \bar{t}_k = \frac{\sum_{d=1}^{D} t_{k}^d \cdot M_{k,d}}{\sum_{d=1}^{D} M_{k,d} + \varepsilon},
\end{equation}
where $t_{k}^d$ denotes the specific timestamp of variable $d$ at step $k$, \(\varepsilon>0\) prevents division by zero. We then define the normalized anomaly of the adjacent time increment:
\begin{equation}
    \hat{\Delta}_k =
    \begin{cases}
        0, & k=1, \\
        \dfrac{\left|\bar{t}_k-\bar{t}_{k-1}\right|}{\max_{k\ge 2}\left|\bar{t}_k-\bar{t}_{k-1}\right|+\varepsilon}, & k\ge 2.
    \end{cases}
\end{equation}
An erratic $\hat{\Delta}_k$ indicates that the discrete time grid is locally stretched or compressed relative to the true system dynamics.

\textbf{(c) Step-level Distortion Definition.}
Synthesizing both spatial collapse and temporal anomaly, we define the step-level distortion as:
\begin{equation}
    \delta^{\text{step}}_{k} = \mathrm{clip}\!\left(\alpha r_k + \beta \hat{\Delta}_k,\; 0,\; 1\right),
\end{equation}
where $\alpha, \beta \ge 0$ balance observable distortion sources without additional learnable parameters, and $\mathrm{clip}(\cdot, 0, 1)$ keeps the value within the valid range of Eq. (5). The $\delta^{\text{step}}_{k}$ serves as a \textit{distortion-aware restoration signal}, guiding the network to recognize slice-level degradation and preserve local manifold consistency.

        \subsubsection{\textbf{Variable-level Distortion}}
Step-level distortion describes slice-wise degradation, but cannot distinguish reliability differences across variables. Therefore, we define a variable-level distortion metric $\delta^{\text{var}}_{k,d}\in[0,1]$ at each position $(k,d)$.

\paragraph{\textbf{(a) Interval Irregularity.}}
For each variable $d$, we compute sampling irregularity only over its observed timestamps. Let $\{t^{d}_i\}_{i=1}^{L_d}$ denote the valid observation times of variable $d$. We quantify the fluctuation of inter-observation intervals as
\begin{equation}
\mathrm{Irr}_d
=
\tanh\!\left(
\mathrm{Std}_{i}\Big(
\log\big(t^{d}_{i}-t^{d}_{i-1}+\varepsilon\big)
\Big)
\right).
\end{equation}
A larger $\mathrm{Irr}_d$ indicates unstable temporal parameterization, under which discrete observations poorly approximate the local neighborhood of the latent trajectory.

\paragraph{\textbf{(b) Local Continuity Fluctuation.}}
Structured missingness often appears in contiguous segments, causing local observation continuity to fluctuate. We measure this effect using a sliding-window statistic over the visibility mask, yielding
\begin{equation}
\mathrm{Den}_{k,d}
=
\tanh\!\Big(
\operatorname{Std}_{r}\big(C_{k,d}\big)
\Big)\in[0,1],
\end{equation}
which reflects the local fluctuation of observation density around position $(k,d)$. $C_{k,d}$ denotes the local observation count of variable $d$ within a radius-$r$ window centered at slice $k$,
computed from the visibility mask $M_{k,d}$, $\operatorname{Std}_{r}(\cdot)$ denotes the windowed standard deviation
with the same radius $r$.

\paragraph{\textbf{(c) Variable-level Distortion.}}
By combining interval irregularity and local continuity fluctuation, we define
\begin{equation}
\delta^{\text{var}}_{k,d}
=
\mathrm{clip}\!\left(
\gamma\,\mathrm{Irr}_d + \lambda\mathrm{Den}_{k,d},\; 0,\; 1
\right),
\end{equation}
where $\gamma$ and $\lambda$ control the relative contributions of the two distortion sources.

\subsection{Step-Level Distortion-aware Embedding}

Given the computed step-level distortion $\delta^{\text{step}}_{k}\in[0,1]$, we inject it into the input embedding to make the backbone distortion-aware.
Specifically, we project the scalar distortion into the model space via a linear transformation:
\begin{equation}
    e^{\text{step}}_k = W_{\text{step}}\,\delta^{\text{step}}_k + b_{\text{step}}
    \in \mathbb{R}^{d_{\text{model}}}.
\end{equation}
Let $E_{\mathrm{val}}(\cdot)$ denote the value embedding applied to the pair $(x_k^d, M_{k,d})$, and $E_{\mathrm{time}}(\cdot)$ the time embedding applied to $t_k^d$.
The distortion-aware embedding at position $(k,d)$ is constructed as
\begin{equation}
    z_k^d
    =
    E_{\mathrm{val}}(x_k^d, M_{k,d})
    + M_{k,d}\,E_{\mathrm{time}}(t_k^d)
    + e^{\text{step}}_k,
\end{equation}
where $e^{\text{step}}_k$ is broadcast to variables within the same slice $k$.

    \subsection{Spatiotemporal Encoder}

Following distortion-aware embedding, we employ a standard spatiotemporal encoder to jointly capture temporal dynamics and inter-variable dependencies.
Given the embedded representation $z_k^d$, we first apply a feature refinement module:
\begin{equation}
    \tilde{z}_k^d = \phi\!\left(W_2\,\phi(W_1 z_k^d)\right),
\end{equation}
where $\phi(\cdot)$ denotes ReLU activation.
Temporal dependencies are then modeled along the slice dimension using Transformer layers:
\begin{equation}
    h^{\text{temp}}_{k,d} = \mathrm{Transformer}\!\left(\{\tilde{z}_k^d\}_{k=1}^{K}\right),
\end{equation}
followed by an adaptive graph neural network module~\cite{li2025sta} to capture inter-variable interactions:
\begin{equation}
    h^{\text{spa}}_{k,d} = \mathrm{GNN}\!\left(\{h^{\text{temp}}_{k,d}\}_{d=1}^{D}\right).
\end{equation}

    \subsection{Variable-Level Distortion-Weighted Aggregation}

After spatiotemporal encoding, we aggregate temporal representations into variable-level features in a distortion-aware manner.
Given the encoded sequence $h_{k,d}$, we first compute a variable-level distortion weight
$\delta^{\text{var}}_{k,d}\in[0,1]$ by combining interval irregularity and local continuity fluctuation.
The aggregation weight is defined as
\begin{equation}
    w_{k,d} = (1-\delta^{\text{var}}_{k,d}) \cdot M_{k,d},
\end{equation}
which downweights highly distorted or unobserved positions.
Weights are normalized along the temporal dimension:
\begin{equation}
    \tilde{w}_{k,d} = \frac{w_{k,d}}{\sum_{k'} w_{k',d} + \varepsilon}.
\end{equation}
The aggregated variable representation is:
\begin{equation}
    h_d = \sum_{k=1}^{K} \tilde{w}_{k,d}\, h^{\text{spa}}_{k,d}.
\end{equation}
This distortion-weighted aggregation biases the representation toward reliable temporal regions while suppressing highly distorted observations.

To further capture inter-variable dependencies after temporal aggregation, we apply a graph neural network over the variable-level representations:
\begin{equation}
    \hat{h}_d = \mathrm{AdaptiveGNN}\!\left(\{h_d\}_{d=1}^{D}\right),
\end{equation}
where adaptive adjacency is learned from data.
This refinement enhances variable representations with global relational context.

\subsection{Forecasting Decoder}

Given the variable-level representations $\hat{h}_d$, predictions at queried timestamps are generated by an MLP.
For a prediction query $(t_j^d, d)$, we concatenate the variable representation with the query time and feed it into the MLP:
\begin{equation}
    \hat{x}_j^d = \mathrm{MLP}\!\left([\hat{h}_d \,\|\, t_j^d]\right),
\end{equation}
where $[\cdot \,\|\, \cdot]$ denotes concatenation.

The model is trained by minimizing the mean squared error (MSE) over all prediction queries:

\begin{equation}
\label{eq:forecast-loss}
\mathcal{L}_{\text{MSE}}
=
\frac{1}{D}
\sum_{d=1}^{D}
\frac{1}{|\mathcal{Q}|}
\sum_{j=1}^{|\mathcal{Q}|}
\left(\hat{x}_{j}^{d}-x_{j}^{d}\right)^{2}.
\end{equation}

\section{Experiments}
    \subsection{Experimental Setup}

\begin{table*}[t]
\centering
\small
\setlength{\tabcolsep}{3pt}
\begin{tabular}{lcccccccc}
\toprule
& \multicolumn{2}{c}{PhysioNet} & \multicolumn{2}{c}{MIMIC} & \multicolumn{2}{c}{Human Activity} & \multicolumn{2}{c}{USHCN} \\
\cmidrule(lr){2-3}\cmidrule(lr){4-5}\cmidrule(lr){6-7}\cmidrule(lr){8-9}
Method
& MSE$\times 10^{-3}$ & MAE$\times 10^{-2}$
& MSE$\times 10^{-2}$ & MAE$\times 10^{-2}$
& MSE$\times 10^{-3}$ & MAE$\times 10^{-2}$
& MSE$\times 10^{-1}$ & MAE$\times 10^{-1}$ \\
\midrule
DLinear~\shortcite{Zeng2022AreTE}        & 41.86$\pm$0.05 & 15.52$\pm$0.03 & 4.90$\pm$0.00 & 16.29$\pm$0.05 & 4.03$\pm$0.01 & 4.21$\pm$0.01 & 6.21$\pm$0.00 & 3.88$\pm$0.02 \\
TimesNet~\shortcite{DBLP:conf/iclr/WuHLZ0L23}       & 16.48$\pm$0.11 & 6.14$\pm$0.03  & 5.88$\pm$0.08 & 13.62$\pm$0.07 & 3.12$\pm$0.01 & 3.56$\pm$0.02 & 5.58$\pm$0.05 & 3.60$\pm$0.04 \\
PatchTST~\shortcite{DBLP:conf/iclr/NieNSK23}       & 12.00$\pm$0.23 & 6.02$\pm$0.14  & 3.78$\pm$0.03 & 12.43$\pm$0.10 & 4.29$\pm$0.14 & 4.80$\pm$0.09 & 5.75$\pm$0.01 & 3.57$\pm$0.02 \\
Crossformer~\shortcite{zhang2023crossformer}    & 6.66$\pm$0.11  & 4.81$\pm$0.11  & 2.65$\pm$0.10 & 9.56$\pm$0.29  & 4.29$\pm$0.20 & 4.89$\pm$0.17 & 5.25$\pm$0.04 & 3.27$\pm$0.09 \\
Graph WaveNet~\shortcite{Wu2019GraphWF}  & 6.04$\pm$0.28  & 4.41$\pm$0.11  & 2.93$\pm$0.09 & 10.50$\pm$0.15 & 2.89$\pm$0.03 & 3.40$\pm$0.05 & 5.29$\pm$0.04 & 3.16$\pm$0.09 \\
MTGNN~\shortcite{Wu2020ConnectingTD}          & 6.26$\pm$0.18  & 4.46$\pm$0.07  & 2.71$\pm$0.23 & 9.55$\pm$0.65  & 3.03$\pm$0.03 & 3.53$\pm$0.03 & 5.39$\pm$0.05 & 3.34$\pm$0.02 \\
StemGNN~\shortcite{DBLP:conf/nips/CaoWDZZHTXBTZ20}        & 6.86$\pm$0.28  & 4.76$\pm$0.19  & 1.73$\pm$0.02 & 7.71$\pm$0.11  & 8.81$\pm$0.37 & 6.90$\pm$0.02 & 5.75$\pm$0.09 & 3.40$\pm$0.09 \\
CrossGNN~\shortcite{10.5555/3666122.3668153}       & 7.22$\pm$0.36  & 4.96$\pm$0.12  & 2.95$\pm$0.16 & 10.82$\pm$0.21 & 3.03$\pm$0.10 & 3.48$\pm$0.08 & 5.66$\pm$0.04 & 3.53$\pm$0.05 \\
FourierGNN~\shortcite{DBLP:conf/nips/YiZFHHWACN23}     & 6.84$\pm$0.35  & 4.65$\pm$0.12  & 2.55$\pm$0.03 & 10.22$\pm$0.08 & 2.99$\pm$0.02 & 3.42$\pm$0.02 & 5.82$\pm$0.06 & 3.62$\pm$0.07 \\
\midrule
GRU-D~\shortcite{cheRecurrentNeuralNetworks2018}          & 5.59$\pm$0.09  & 4.08$\pm$0.05  & 1.76$\pm$0.03 & 7.53$\pm$0.09  & 2.94$\pm$0.05 & 3.53$\pm$0.06 & 5.54$\pm$0.38 & 3.40$\pm$0.28 \\
SeFT~\shortcite{Horn2019SetFF}           & 9.22$\pm$0.18  & 5.40$\pm$0.08  & 1.87$\pm$0.01 & 7.84$\pm$0.08  & 12.20$\pm$0.17& 8.43$\pm$0.07 & 5.80$\pm$0.19 & 3.70$\pm$0.11 \\
RainDrop~\shortcite{DBLP:conf/iclr/ZhangZTZ22}       & 9.82$\pm$0.08  & 5.57$\pm$0.06  & 1.99$\pm$0.03 & 8.27$\pm$0.07  & 14.92$\pm$0.14& 9.45$\pm$0.05 & 5.78$\pm$0.22 & 3.67$\pm$0.17 \\
Warpformer~\shortcite{Zhang2023WarpformerAM}     & 5.94$\pm$0.35  & 4.21$\pm$0.12  & 1.73$\pm$0.04 & 7.58$\pm$0.13  & 2.79$\pm$0.04 & 3.39$\pm$0.03 & 5.25$\pm$0.05 & 3.23$\pm$0.05 \\
\midrule
mTAND~\shortcite{DBLP:conf/iclr/ShuklaM21}          & 6.23$\pm$0.24  & 4.51$\pm$0.17  & 1.85$\pm$0.06 & 7.73$\pm$0.13  & 3.22$\pm$0.07 & 3.81$\pm$0.07 & 5.33$\pm$0.05 & 3.26$\pm$0.10 \\
Latent-ODE~\shortcite{rubanova2019latent}     & 6.05$\pm$0.57  & 4.23$\pm$0.26  & 1.89$\pm$0.19 & 8.11$\pm$0.52  & 3.34$\pm$0.11 & 3.94$\pm$0.12 & 5.62$\pm$0.03 & 3.60$\pm$0.12 \\
CRU~\shortcite{DBLP:conf/icml/SchirmerELR22}            & 8.56$\pm$0.26  & 5.16$\pm$0.09  & 1.97$\pm$0.02 & 7.93$\pm$0.19  & 6.97$\pm$0.78 & 6.30$\pm$0.47 & 6.09$\pm$0.17 & 3.54$\pm$0.18 \\
Neural Flow~\shortcite{10.5555/3540261.3541892}    & 7.20$\pm$0.07  & 4.67$\pm$0.04  & 1.87$\pm$0.05 & 8.03$\pm$0.19  & 4.05$\pm$0.13 & 4.46$\pm$0.09 & 5.35$\pm$0.05 & 3.25$\pm$0.05 \\
tPatchGNN~\shortcite{pmlr-v235-zhang24bw}      & 4.98$\pm$0.08  & 3.72$\pm$0.03  & \second{1.69$\pm$0.03} & 7.22$\pm$0.09  & \second{2.66$\pm$0.03} & 3.15$\pm$0.02  & 5.00$\pm$0.04 & \second{3.08$\pm$0.04} \\
GraFITi~\shortcite{yalavarthi2024grafiti}        & 6.02$\pm$0.06  & 3.73$\pm$0.03  & 1.71$\pm$0.02 & \best{6.94$\pm$0.03} & 2.73$\pm$0.03 & \second{3.14$\pm$0.02} & 5.09$\pm$0.03 & 3.09$\pm$0.04 \\
TimeCHEAT~\shortcite{liu2025timecheat}     & 5.05$\pm$0.08  & 3.89$\pm$0.04  & 1.70$\pm$0.01 & 7.40$\pm$0.09  & 4.06$\pm$0.06 & 4.65$\pm$0.04  & \best{4.42$\pm$0.04} & 3.10$\pm$0.04 \\
HyperIMTS~\shortcite{DBLP:conf/icml/LiL0ZL025}     & \best{4.59$\pm$0.03} & 4.50$\pm$0.04  & 1.72$\pm$0.03 & 7.23$\pm$0.04  & 4.36$\pm$0.06 & 4.12$\pm$0.08  & 5.21$\pm$0.03 & 3.21$\pm$0.07 \\
APN*~\shortcite{Liu2025RethinkingIT}            & 4.99$\pm$0.06  & \second{3.70$\pm$0.07} & 1.70$\pm$0.01 & 7.33$\pm$0.07  & 2.83$\pm$0.02 & 3.23$\pm$0.03  & 5.69$\pm$0.09 & 3.51$\pm$0.16 \\
\midrule
Ours                  & \second{4.96$\pm$0.09} & \best{3.63$\pm$0.04} & \best{1.67$\pm$0.08} & \second{7.16$\pm$0.09} & \best{2.57$\pm$0.04} & \best{3.10$\pm$0.03} & \second{4.95$\pm$0.06} & \best{3.05$\pm$0.05} \\
\bottomrule
\end{tabular}
\normalsize
\caption{Overall performance evaluated by MSE and MAE (mean $\pm$ std). The best and second-best results are highlighted in bold and underlined type, respectively.}
\label{tab:perf_four_datasets}
\end{table*}

        \subsubsection{\textbf{Implementation Details}}

All experiments are conducted on a single NVIDIA H100 GPU. We implement all models in PyTorch and optimize them with Adam by minimizing the objective in Eq.~\eqref{eq:forecast-loss}. Performance is evaluated using Mean Squared Error (MSE) and Mean Absolute Error (MAE). Unless otherwise specified, we use a hidden dimension of $D{=}64$, batch size 32, and an initial learning rate of $1\times10^{-3}$ for all datasets. We train for up to 200 epochs with early stopping (patience 20). To ensure robustness, we repeat each experiment five times with random seeds $\{1,2,3,4,5\}$ and report the mean and standard deviation.

    \subsection{Main Results}

We compare ManiDF with a broad range of baselines on four challenging IMTS benchmarks, as summarized in \textbf{Table~\ref{tab:perf_four_datasets}}. ManiDF achieves the best results on 5 out of 8 dataset--metric pairs and ranks second on the remaining three, showing consistent rather than dataset-specific gains. In particular, it obtains the lowest MAE on PhysioNet and USHCN, the lowest MSE on MIMIC, and the best MSE/MAE on Human Activity. These results also demonstrate strong cross-domain robustness, as the evaluated datasets cover healthcare, biomechanics, and climate science with diverse temporal dynamics and irregular missing patterns.

\begin{table*}[t]
\centering
\small
\setlength{\tabcolsep}{3pt}

\begin{tabular}{lcccccccc}
\toprule

Method
& \multicolumn{2}{c}{PhysioNet}
& \multicolumn{2}{c}{USHCN}
& \multicolumn{2}{c}{Human Activity}
& \multicolumn{2}{c}{MIMIC} \\

\cmidrule(lr){2-3}
\cmidrule(lr){4-5}
\cmidrule(lr){6-7}
\cmidrule(lr){8-9}

& MSE$\times10^{-3}$
& MAE$\times10^{-2}$
& MSE$\times10^{-1}$
& MAE$\times10^{-1}$
& MSE$\times10^{-3}$
& MAE$\times10^{-2}$
& MSE$\times10^{-2}$
& MAE$\times10^{-2}$ \\

\midrule

w/o Emb
& 5.41$\pm$0.09
& 3.99$\pm$0.10
& 5.24$\pm$0.04
& 3.21$\pm$0.04
& 2.68$\pm$0.02
& 3.17$\pm$0.05
& 1.79$\pm$0.08
& 7.51$\pm$0.06 \\

w/o Agg
& 5.16$\pm$0.07
& 3.76$\pm$0.06
& 5.42$\pm$0.05
& 3.26$\pm$0.05
& 2.69$\pm$0.02
& 3.20$\pm$0.02
& 1.90$\pm$0.09
& 7.64$\pm$0.08 \\

w/o Both
& 5.29$\pm$0.08
& 3.82$\pm$0.07
& 5.26$\pm$0.04
& 3.32$\pm$0.07
& 2.74$\pm$0.03
& 3.21$\pm$0.06
& 1.79$\pm$0.07
& 7.37$\pm$0.07 \\

\midrule

Ours
& \textbf{4.96$\pm$0.09}
& \textbf{3.63$\pm$0.04}
& \textbf{4.95$\pm$0.06}
& \textbf{3.05$\pm$0.05}
& \textbf{2.57$\pm$0.04}
& \textbf{3.10$\pm$0.04}
& \textbf{1.67$\pm$0.08}
& \textbf{7.16$\pm$0.09}

\\

\bottomrule
\end{tabular}
\normalsize
\caption{Ablation study on different components. Best results are in bold.}
\label{tab:ablation}

\end{table*}
    \subsection{Ablation Studies}

We conduct an ablation study with three variants: w/o Emb, removing the Step-level Distortion Embedding; w/o Agg, replacing Variable-level Distortion-Weighted Aggregation with mean aggregation; and w/o Both, removing both components. As shown in \textbf{Table~\ref{tab:ablation}}, ManiDF consistently achieves the best performance, confirming the necessity of explicitly modeling manifold distortion. The degradation of w/o Emb suggests that distortion-based aggregation requires step-level semantic guidance to avoid structural noise, while the gap between w/o Agg and the full model shows that mean aggregation cannot effectively suppress unreliable observations. These results demonstrate that embedding-level restoration and aggregation-level reliability weighting are complementary for resolving series-level manifold distortion.

\subsection{Analysis of Series-Level Manifold Distortion}

\begin{figure}[h]
    \centering
    \includegraphics[width=0.9\columnwidth]{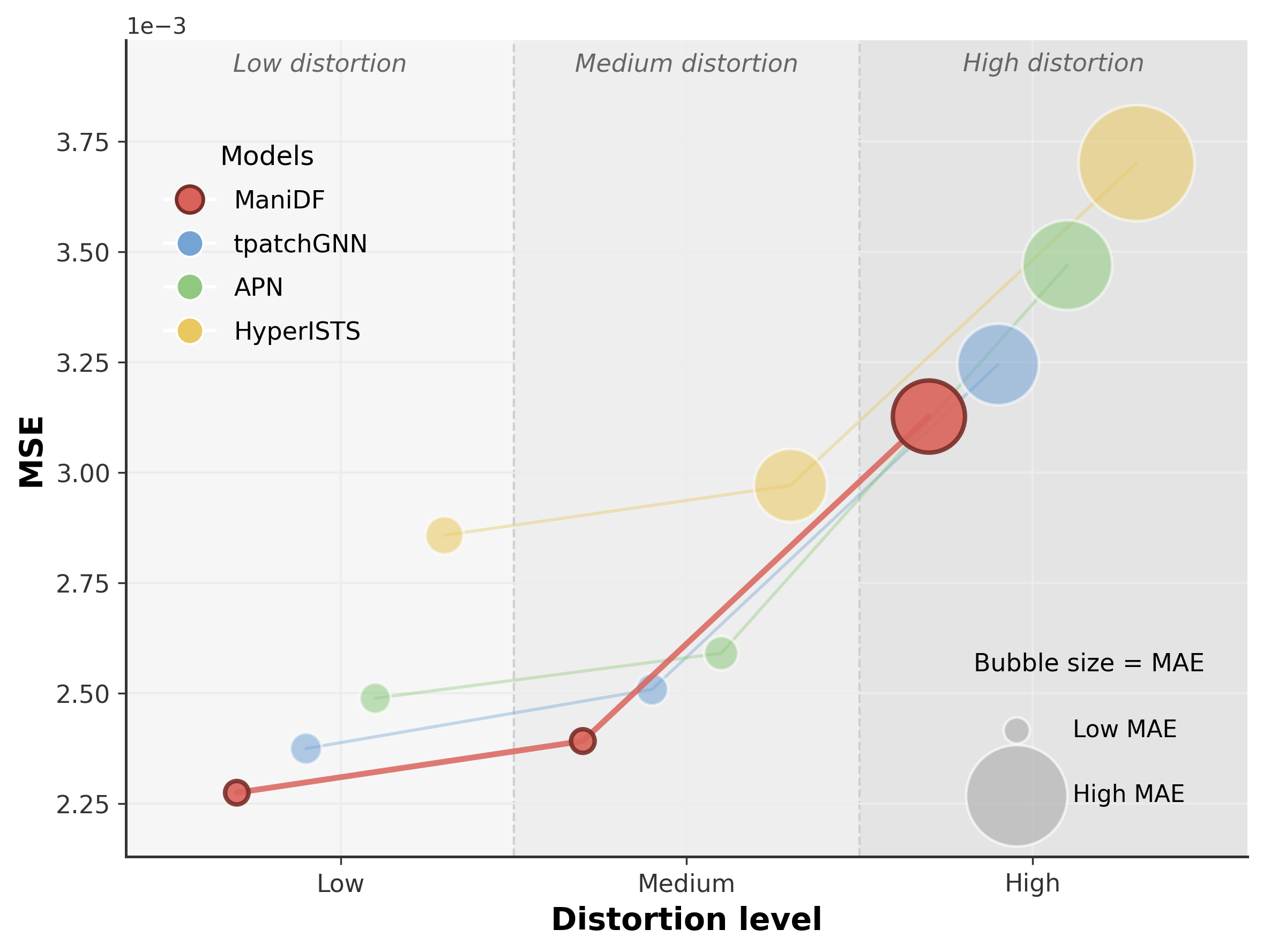}
    \caption{Prediction performance under different levels of series-level manifold distortion.}
    \label{fig:distortion}
\end{figure}

To investigate the impact of series-level manifold distortion on IMTSF, we compute the distortion rate of each test sample using the Manifold Distortion Field and partition the samples into Low, Medium, and High distortion groups. MSE and MAE are evaluated separately within each group. Due to space constraints, we report Human Activity as a representative example in Fig.~\ref{fig:distortion}. As shown, distortion exhibits a structured relationship with prediction error rather than behaving as random noise: higher distortion leads to larger errors for baseline methods, indicating that irregular missing patterns can disrupt the underlying semantics of the sequence. In contrast, ManiDF maintains a favorable MSE--MAE trade-off across distortion levels, demonstrating the effectiveness of explicitly modeling and restoring series-level manifold distortion.

\begin{figure}[!htbp]
    \centering
    \includegraphics[width=\columnwidth]{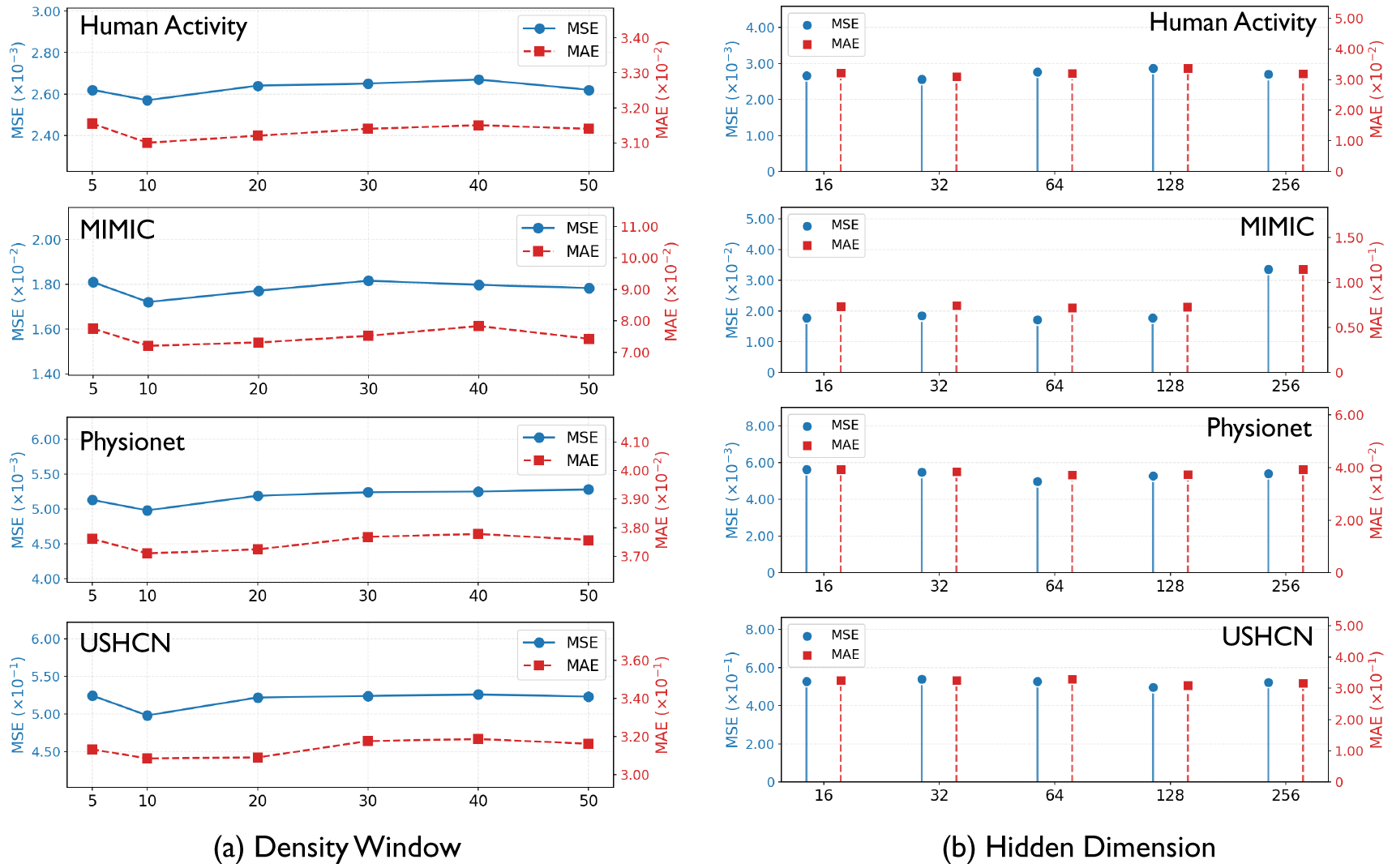}
    \caption{Parameter sensitivity of ManiDF with respect to density window size (left) and hidden dimension (right) across four datasets, evaluated by MSE and MAE.}
    \label{fig:sentity}
\end{figure}

\subsection{Parameter Sensitivity}

Fig.~\ref{fig:sentity} shows that ManiDF is insensitive to the density window size and hidden dimension. Varying the density window causes only minor performance fluctuations, and increasing the hidden dimension brings limited gains after moderate sizes. This suggests that ManiDF does not rely on careful hyperparameter tuning and remains effective under compact model settings.

\section{Conclusion}
This paper formalizes the phenomenon of Series-Level Manifold Distortion in IMTSF under irregular missing patterns. Theoretically, we prove that the finite-step temporal representation construction in TRC can lead to unavoidable geometric distortion of the latent manifold as sampling gaps increase. Accordingly, we propose ManiDF, shifting the paradigm toward explicit, distortion-aware restoration. By constructing a computable Manifold Distortion Field, ManiDF injects step-level distortion into temporal embeddings to guide semantic restoration and leverages variable-level distortion to regulate weighted aggregation, thereby suppressing unreliable observations. Extensive experiments demonstrate that ManiDF significantly outperforms state-of-the-art baselines in both accuracy and robustness across diverse domains.

\section*{Acknowledgments}
This work was supported by the National Natural Science Foundation of China (NSFC) under Grant Nos.~62606511, 62372430, and 62502505, the Youth Innovation Promotion Association of the Chinese Academy of Sciences (No.~2023112), the Postdoctoral Fellowship Program of the China Postdoctoral Science Foundation (CPSF) under Grant Nos.~GZC20260905 and GZC20251078, the China Postdoctoral Science Foundation under Grant No.~2025M77154, and HUA Innovation funding. We thank the anonymous reviewers for their time and constructive feedback.

\bibliography{my_ref}

\clearpage
\appendix
\section{Appendix A: Phase-Space Reconstruction for Manifold Visualization}
\label{app:psr}

\subsection{\textbf{A.1 Rationale for Phase-Space Reconstruction}}
\label{app:psr:rationale}
Under the manifold hypothesis, an IMTS trajectory can be viewed as evolving on a latent semantic manifold, while irregular missing patterns (structured missingness and asynchrony) may fracture this geometry. Phase Space Reconstruction (PSR) probes this geometry via delay-coordinate embedding. Given a scalar series $x(t)$, PSR constructs an $m$-dimensional embedding
\begin{equation}
\mathbf{z}(t)=\big[x(t),\,x(t+\tau),\,\ldots,\,x(t+(m-1)\tau)\big]\in\mathbb{R}^{m},
\label{eq:psr}
\end{equation}
which preserves the underlying trajectory geometry up to a smooth transform under mild conditions (Takens-style embedding). Consequently, coherent versus fragmented structures in the reconstructed space provide qualitative evidence of the presence and severity of \emph{Series-Level Manifold Distortion}.

\subsection{\textbf{A.2 PSR Visualization Protocol}}
\label{app:psr:setup}
We generate PSR plots using \emph{test-set} observations from all four datasets. For each dataset, we select a representative variable and collect all valid values across the entire test split using the observation masks, then concatenate them into a long 1D sequence for visualization. We set $m{=}3$ and visualize the 3D embedding $(x(t),x(t+\tau),x(t+2\tau))$ as a point cloud, with point colors indicating KDE-based density. Three panels (GT, APN, and ManiDF) are plotted for qualitative comparison.

\section{Appendix B: A Formal Justification of Series-Level Manifold Distortion}
\label{app:theory_distortion}

In this section, we formalize how large sampling intervals in IMTS inherently induce \textit{Series-Level Manifold Distortion}. We demonstrate that, under such conditions, the finite-step Temporal Representation Construction (TRC) makes it difficult to preserve the latent manifold geometry.

\subsection{B.1 Problem Setup}

Let $\mathcal{M}$ be a compact $d$-dimensional Riemannian manifold equipped with a geodesic distance metric $d_{\mathcal{M}}(\cdot,\cdot)$. We consider the latent state process as a continuous trajectory $\gamma(t):[0,T]\to\mathcal{M}$ evolving on $\mathcal{M}$. The ideal observation vector $\mathbf{x}^*(t) \in \mathbb{R}^D$ is defined via a bi-Lipschitz observation map $h: \mathcal{M} \to \mathbb{R}^D$ such that:
\[
\mathbf{x}^*(t) = h(\gamma(t)).
\]

\subsection{B.2 Assumptions on the Observation Map and TRC}
\noindent\textbf{\textit{Definition 1: Bi-Lipschitz Observation Map.}}\cite{DBLP:conf/icml/AnilLG19}
The map $h$ is \emph{bi-Lipschitz} if there exist constants $0<\alpha\le \beta<\infty$ such that for all $\gamma(u),\gamma(v)\in\mathcal{M}$:
\begin{equation}
\label{eq:bilip_h}
\begin{aligned}
\alpha\, d_{\mathcal{M}}(\gamma(u),\gamma(v)) &\le \|h(\gamma(u))-h(\gamma(v))\| \\
&\le \beta\, d_{\mathcal{M}}(\gamma(u),\gamma(v)).
\end{aligned}
\end{equation}
This ensures that the ideal observation space faithfully preserves the geometry of the latent manifold.

\noindent\textbf{\textit{Irregular Sampling as Intrinsic Distortion.}}
Let $\mathcal{T}=\{t_k\}_{k=1}^K$ be the global unified timestamp set. The maximal temporal gap is defined as $\Delta_{\max} = \max_k (t_{k+1}-t_k)$. In IMTS, the inherent sparsity means the manifold is only observed at fractured intervals, inducing metric expansion where the geodesic distance $d_{\mathcal{M}}(\gamma(t_k), \gamma(t_{k+1}))$ scales with $\Delta_{\max}$.

\noindent\textbf{\textit{Assumption 1: Bounded-step Temporal Representation Construction.}}
A TRC operator $\Phi$ maps irregular observations to a discrete representation $\{z_k\}_{k=1}^K$ where the representation step is constrained by a constant $C_\Phi > 0$ independent of $\Delta_{\max}$:
\begin{equation}
\label{eq:bounded_step}
\|z_{k+1}-z_k\| \le C_\Phi.
\end{equation}
 This assumption captures the essence of TRC: regardless of how long the true-time gap is, TRC assigns adjacent discrete indices, hence the representation change per index step cannot scale with the physical gap length.

\noindent\textbf{\textit{Assumption 2: Non-degenerate dynamics over a maximal gap.}}
There exists a \emph{maximal gap} $(t_k,t_{k+1})$ with $t_{k+1}-t_k=\Delta_{\max}$ such that the ideal observation trajectory maintains a positive speed lower bound:
\begin{equation}
\label{eq:nondeg}
\|\dot{\mathbf{x}}^*(t)\| \ge v_x > 0,\quad \forall\, t\in[t_k,t_{k+1}].
\end{equation}
\noindent This mild condition rules out the degenerate case where the system is (nearly) stationary throughout the entire missing interval.

\subsection{B.3 Observation-Space Displacement under Large Sampling Gaps}
\noindent\textbf{\textit{Lemma 1: Large gaps imply large changes in observation space.}}
\label{lem:obs_gap}
Under Assumption 2, for the maximal gap $(t_k,t_{k+1})$ where $t_{k+1}-t_k = \Delta_{\max}$, the displacement in the ideal observation space satisfies:
\begin{equation}
\label{eq:obs_lower}
\|\mathbf{x}^*(t_{k+1}) - \mathbf{x}^*(t_k)\| \ge v_x\,\Delta_{\max}.
\end{equation}

\textbf{Proof: }
By the fundamental theorem of calculus, the change in the ideal observation vector over the interval $[t_k, t_{k+1}]$ is the integral of its velocity:
\[
\mathbf{x}^*(t_{k+1}) - \mathbf{x}^*(t_k) = \int_{t_k}^{t_{k+1}} \dot{\mathbf{x}}^*(t) dt.
\]
Taking the norm on both sides and applying the property of integrals, we have:
\[
\begin{aligned}
\|\mathbf{x}^*(t_{k+1}) - \mathbf{x}^*(t_k)\| &= \left\| \int_{t_k}^{t_{k+1}} \dot{\mathbf{x}}^*(t) dt \right\| \\
&\ge \int_{t_k}^{t_{k+1}} \|\dot{\mathbf{x}}^*(t)\| dt.
\end{aligned}
\]
Substituting the speed lower bound $\|\dot{\mathbf{x}}^*(t)\| \ge v_x$ from Assumption 2:
\[
\begin{aligned}
\|\mathbf{x}^*(t_{k+1}) - \mathbf{x}^*(t_k)\| &\ge \int_{t_k}^{t_{k+1}} v_x dt \\
&= v_x (t_{k+1} - t_k) = v_x \Delta_{\max}.
\end{aligned}
\]
This completes the proof, showing that large sampling intervals directly induce significant metric deviations.

\subsection{B.4 Geometric Limitation of Temporal Representation Construction}
\newcounter{appendixproposition}
\refstepcounter{appendixproposition}
\noindent\textbf{\textit{Proposition \theappendixproposition: Geometric Limitation of TRC under Large Sampling Gaps.}}
\label{prop:manifold_instability}

Assume the ideal observation map $h$ is bi-Lipschitz with constants $(\alpha,\beta)$ as in Definition 1. Under Assumptions 1--2, any constant $L$ that satisfies the following bi-Lipschitz-type metric equivalence between the TRC representation $\{z_k\}$ and the manifold $\mathcal{M}$:
\begin{equation}
\label{eq:bilip_rep}
\begin{aligned}
\frac{1}{L}\, d_{\mathcal{M}}(\gamma(t_i),\gamma(t_j)) &\le \|z_i-z_j\| \\
&\le L\, d_{\mathcal{M}}(\gamma(t_i),\gamma(t_j)),\quad \forall\, i,j,
\end{aligned}
\end{equation}
must satisfy the following lower bound:
\begin{equation}
\label{eq:L_lower}
L \;\ge\; \frac{v_x}{\beta\,C_\Phi}\,\Delta_{\max}.
\end{equation}
Consequently, as the sampling interval $\Delta_{\max}$ becomes large, no $\Delta_{\max}$-independent constant $L$ exists for TRC representations. This proves that the finite-step structure of TRC fails to accommodate the intrinsic metric expansion of IMTS, leading to unavoidable \textit{Series-Level Manifold Distortion}.

\textbf{Proof:}
Consider the maximal gap pair $(t_k, t_{k+1})$ where $t_{k+1} - t_k = \Delta_{\max}$. From \textbf{Lemma 1}, the displacement in the ideal observation space satisfies:
\begin{equation}
\label{eq:proof_step1}
\|\mathbf{x}^*(t_{k+1}) - \mathbf{x}^*(t_k)\| \ge v_x \Delta_{\max}.
\end{equation}
According to the upper bound of the bi-Lipschitz property of $h$ in Definition 1, we have $\|\mathbf{x}^*(t_{k+1}) - \mathbf{x}^*(t_k)\| \le \beta d_{\mathcal{M}}(\gamma(t_{k+1}), \gamma(t_k))$. Substituting this into \eqref{eq:proof_step1} yields:
\begin{equation}
\label{eq:proof_step2}
d_{\mathcal{M}}(\gamma(t_{k+1}), \gamma(t_k)) \ge \frac{1}{\beta} \|\mathbf{x}^*(t_{k+1}) - \mathbf{x}^*(t_k)\| \ge \frac{v_x}{\beta} \Delta_{\max}.
\end{equation}
Applying the lower bound of the representation metric equivalence in \eqref{eq:bilip_rep} to the index pair $(k, k+1)$ and incorporating the TRC step constraint from \textbf{Assumption 1}:
\begin{equation}
\label{eq:proof_step3}
\frac{1}{L} d_{\mathcal{M}}(\gamma(t_{k+1}), \gamma(t_k)) \le \|z_{k+1} - z_k\| \le C_\Phi.
\end{equation}
Rearranging \eqref{eq:proof_step3} and substituting the manifold distance lower bound from \eqref{eq:proof_step2}, we obtain:
\begin{equation}
\label{eq:proof_step4}
L \ge \frac{d_{\mathcal{M}}(\gamma(t_{k+1}), \gamma(t_k))}{C_\Phi} \ge \frac{v_x}{\beta C_\Phi} \Delta_{\max}.
\end{equation}
Since $L$ scales linearly with $\Delta_{\max}$, the distortion becomes unbounded as the missing rate increases, which completes the proof. This inequality provides a lower bound for the distortion: it is not merely a numerical error, but a structural consequence of the mismatch between the continuous manifold evolution and the discrete index-based representation.

\subsection{B.5 Interpretation and Implications}
\noindent \textbf{\textit{Interpretation (The Genesis and Exacerbation of Distortion).}}
Proposition~\ref{prop:manifold_instability} clarifies the dual nature of \emph{Series-Level Manifold Distortion}. First, large sampling gaps $\Delta_{\max}$ act as an intrinsic source of "metric injury," where the latent trajectory evolves significantly without being observed. Second, the finite-step TRC framework exacerbates this by forcing these expansive physical transitions into fixed-size discrete representation steps. Mathematically, this manifests as the explosion of the bi-Lipschitz constant $L$, signifying a total collapse of the local neighborhood geometry. This theoretical insight suggests that to faithfully process IMTS, a model must move beyond finite-step temporal representation construction and explicitly characterize the degree of distortion to restore the latent manifold's metric integrity.

\section{Appendix C: Supplementary Experimental Results}
    \subsection{C.1 Computational Efficiency}

Table \ref{tab:efficiency} indicates that ManiDF is lightweight and efficient in practice. It uses only 0.31M parameters and has the lowest memory footprint (5.25MB), while requiring just 6.40s per epoch—faster than tPatchGNN (9.74s) and about 12–14× faster than HyperIMTS (88.86s) and TimeCHEAT (75.79s). Together with the strong results in Table \ref{tab:perf_four_datasets}, this suggests a favorable efficiency–effectiveness trade-off, making ManiDF practical for large-scale irregular time-series applications.
\begin{table}[h]
\centering
\caption{Efficiency comparison of different models.}
\label{tab:efficiency}
\small
\setlength{\tabcolsep}{5pt}
\begin{tabular}{lccc}
\toprule
Model & \makecell{Number of\\Parameters (M)} & \makecell{Memory\\Usage (MB)} & \makecell{Epoch\\Time (s)} \\
\midrule
ManiDF (Ours) & 0.31  & 5.25   & 6.40  \\
tPatchGNN     & 0.35  & 10.55     & 9.74  \\
HyperIMTS     & 0.11  & 7.38  & 88.86 \\
TimeCHEAT      & 0.67    & 6.05      & 75.79 \\
\bottomrule
\end{tabular}
\end{table}

\begin{table*}[htbp]
\centering
\caption{Performance comparison (MSE and MAE) of different models on four datasets across varying distortion levels (Low, Medium, High, and Overall).}
\label{tab:distortion_performance}

\begin{tabular}{llcccccccc}
\toprule
\multirow{2}{*}{\textbf{Dataset}} & 
\multirow{2}{*}{\textbf{Model}} & 
\multicolumn{2}{c}{\textbf{Low}} & 
\multicolumn{2}{c}{\textbf{Medium}} & 
\multicolumn{2}{c}{\textbf{High}} & 
\multicolumn{2}{c}{\textbf{Overall}} \\

\cmidrule(lr){3-4}
\cmidrule(lr){5-6}
\cmidrule(lr){7-8}
\cmidrule(lr){9-10}

& & 
\textbf{MSE} & 
\textbf{MAE} & 
\textbf{MSE} & 
\textbf{MAE} & 
\textbf{MSE} & 
\textbf{MAE} & 
\textbf{MSE} & 
\textbf{MAE} \\

\midrule

\multirow{4}{*}{\textbf{MIMIC} ($\times10^{-2}$)}

& \textbf{ManiDF} 
& \best{1.63} & \best{6.71} 
& \best{1.73} & \best{7.20} 
& \best{1.21} & \best{6.36} 
& \best{1.69} & \best{7.17} \\

& tPatchGNN 
& 1.68 & 7.36 
& 1.82 & 7.82 
& 1.25 & 6.92 
& 1.73 & 7.79 \\

& HyperIMTS 
& 1.66 & \second{6.86} 
& 1.76 & \second{7.35} 
& 1.24 & \second{6.51} 
& 1.72 & \second{7.32} \\

& APN 
& \second{1.65} & \second{6.86} 
& \second{1.75} & \second{7.35} 
& \second{1.23} & \second{6.51} 
& \second{1.71} & \second{7.32} \\

\midrule

\multirow{4}{*}{\textbf{Physionet} ($\times10^{-3}$)}

& \textbf{ManiDF} 
& \second{4.61} & \second{35.74} 
& \second{5.19} & \best{37.29} 
& \second{6.15} & \second{41.66} 
& \second{4.78} & \second{36.96} \\

& tPatchGNN 
& 4.70 & 37.49 
& 5.37 & 39.06 
& 6.33 & 42.95 
& 5.04 & 38.59 \\

& HyperIMTS 
& \best{4.34} & \best{35.51} 
& \best{5.03} & \second{37.67} 
& \best{5.67} & \best{41.09} 
& \best{4.66} & \best{36.63} \\

& APN 
& 4.67 & 36.08 
& 5.24 & 37.78 
& 6.23 & 41.75 
& 4.89 & 37.15 \\

\midrule

\multirow{4}{*}{\textbf{USHCN} ($\times10^{-1}$)}

& \textbf{ManiDF} 
& \best{4.90} & \best{2.98} 
& \best{3.94} & \best{2.92} 
& \best{6.33} & \best{3.16} 
& \best{5.05} & \best{3.09} \\

& tPatchGNN 
& \second{5.07} & \second{3.13} 
& \second{4.12} & \second{3.05} 
& 6.45 & \second{3.21} 
& \second{5.21} & \second{3.13} \\

& HyperIMTS 
& 5.10 & 3.30 
& 4.27 & 3.28 
& \second{6.42} & 3.37 
& 5.26 & 3.32 \\

& APN 
& 5.69 & 3.81 
& 4.76 & 3.74 
& 7.05 & 3.86 
& 5.82 & 3.81 \\

\midrule

\multirow{4}{*}{\textbf{Human Activity} ($\times10^{-3}$)}

& \textbf{ManiDF }
& \best{2.28} & \best{29.56} 
& \best{2.39} & \best{29.64} 
& \best{3.13} & \best{34.11} 
& \best{2.57} & \best{30.97} \\

& tPatchGNN 
& \second{2.38} & 30.52 
& \second{2.51} & \second{30.56} 
& \second{3.25} & \second{35.00} 
& \second{2.68} & \second{31.87} \\

& HyperIMTS 
& 2.86 & 31.07 
& 2.97 & 34.19 
& 3.70 & 38.54 
& 3.05 & 35.46 \\

& APN 
& 2.49 & \second{30.47} 
& 2.59 & 30.74 
& 3.47 & 35.82 
& 2.82 & 32.16 \\

\bottomrule
\end{tabular}

\end{table*}

\subsection{C.2 Additional Analysis against Distortion}
\label{app:distortion_analysis}

Table~\ref{tab:distortion_performance} reports distortion-stratified IMTSF results (MSE/MAE) on all four datasets, where test samples are grouped into Low, Medium, and High \emph{Series-Level Manifold Distortion} according to irregular missing patterns (including structured missingness and cross-variable asynchrony). These results provide quantitative evidence that distortion reflects meaningful semantic disruption rather than random noise, and they further support the practical benefits of explicitly modeling distortion via our Manifold Distortion Field instead of relying on TRC-style temporal regularization.

\textbf{Distortion reflects dataset-dependent semantics.}
Distortion exhibits structured, dataset-dependent effects on IMTSF error rather than behaving as noise. On USHCN, higher distortion leads to larger errors (e.g., ManiDF MSE: 0.4905/0.3943/0.6334 for Low/Medium/High), consistent with \emph{Trajectory Fragmentation} under severe irregular missing patterns. Conversely, on MIMIC, High-distortion samples are often easier (e.g., ManiDF MSE: 0.0121 vs.\ 0.0163/0.0173), aligning with \emph{Informative Missingness} where sparsity can indicate stable clinical states.

\textbf{Benefits of explicit distortion restoration for IMTSF.}
ManiDF remains robust across distortion levels and achieves strong (often best) performance. It yields consistent gains on USHCN (Overall MSE/MAE: 0.5052/0.3085) with a clear High-distortion advantage over APN (0.6334 vs.\ 0.7050, $\sim$10\% relative reduction), and attains the best errors on Human Activity (Overall MSE/MAE: 0.002569/0.030972) and MIMIC (notably in the High group). On PhysioNet, ManiDF stays competitive, suggesting explicit distortion modeling does not introduce adverse effects. Overall, these results support our motivation that irregular missing patterns affect the latent semantic space, and that distortion-aware restoration offers a principled alternative to TRC without injecting pseudo-temporal steps or synthetic synchronization.

\section{Appendix D: Dataset and Baseline Details}

\subsection{D.1 Dataset Statistics}
\begin{table}[h]
\centering
\caption{Statistics of the four datasets used for IMTSF. “Samples” denotes the total number of sample sequences, “Vars” the number of variables, “Missing ratio” the proportion of missing observations, “Max length” the maximum sequence length, “Sample” the number of effective samples after preprocessing, and “Avg obs.” the average number of observations per sample.}
\small
\resizebox{\columnwidth}{!}{
\begin{tabular}{lcccc}
\toprule
Statistic & PhysioNet & USHCN & Human Activity & MIMIC \\
\midrule
Samples 
& 12,000 
& 26,736 
& 5,400 
& 23,457 \\

Vars 
& 41 
& 5 
& 12 
& 96 \\

Missing ratio 
& 85.7\% 
& 95.0\% 
& 75.0\% 
& 96.7\% \\

Max length 
& 47 
& 337 
& 131 
& 96 \\

Sample 
& 11,981 
& 1,114 
& 1,359 
& 21,250 \\

Avg obs. 
& 308.6 
& 313.5 
& 362.2 
& 144.6 \\

\bottomrule
\end{tabular}
}
\label{tab:overall_dataset_summary_singlecol}
\end{table}
\label{app:dataset_details}
We provide additional dataset-specific details for the IMTSF setting. All benchmarks are IMTS datasets spanning healthcare, biomechanics, and climate science. We use a 6:2:2 train/validation/test split.

\begin{itemize}
  \item \textbf{PhysioNet} (Mortality Prediction Challenge 2012) consists of ICU records from the first 48 hours of stay, with 36 irregularly sampled physiological variables and 5 static demographic features. For forecasting, we use observations from the first 24 hours as context to predict measurements in the subsequent 24 hours.

  \item \textbf{MIMIC} is a large-scale critical care database. We construct 48-hour ICU trajectories with 96 clinical variables per patient. The forecasting task uses the initial 24-hour window to predict the following 24 hours.

  \item \textbf{Human Activity} contains 12 variables derived from irregular 3D localization signals collected by multiple sensors. We segment the raw streams into 5,400 samples, each spanning 4,000 milliseconds. For forecasting, the first 3,000 milliseconds are used to predict sensor values in the remaining 1,000 milliseconds.

  \item \textbf{USHCN} includes daily measurements of 5 meteorological variables collected from 1,114 weather stations. Following standard preprocessing, we retain 5\% of observations per station during 1996--1999 and chunk the data into 26,736 samples, each covering 25 consecutive months. For IMTSF, observations from the preceding 24 months are used to predict climate variables in the subsequent month.
\end{itemize}

\label{app:baseline_details}

\subsection{D.2 Dataset-Specific Experimental Settings}

To complement Table~\ref{tab:perf_four_datasets}, we provide concise descriptions and code sources for the baselines used in our benchmark. The baselines span regular MTS forecasting and irregular multivariate time-series forecasting (IMTSF), including models originally developed for other irregular-time-series tasks but applicable to forecasting after standard adaptation (e.g., using prediction heads and utilizing timestamps/masks when supported). We primarily follow official implementations; otherwise, we rely on widely adopted community codebases and keep evaluation under the same protocol and data splits.

\textbf{(1) Regularly-Sampled MTS Forecasting Baselines:}

\noindent \textbf{DLinear}\cite{Zeng2022AreTE}\footnote{Code: \url{https://github.com/cure-lab/LTSF-Linear}}
models trend and residual/seasonal components with lightweight linear mappings and serves as a strong linear reference.

\noindent \textbf{TimesNet}\cite{DBLP:conf/iclr/WuHLZ0L23}\footnote{Code: \url{https://github.com/thuml/TimesNet}}
captures multi-period temporal patterns via frequency-aware modeling blocks.

\noindent \textbf{PatchTST}\cite{DBLP:conf/iclr/NieNSK23}\footnote{Code: \url{https://github.com/yuqinie98/PatchTST}}
performs patch-wise self-attention to improve long-range dependency modeling with efficient tokenization.

\noindent \textbf{Crossformer}\cite{zhang2023crossformer}\footnote{Code: \url{https://github.com/Thinklab-SJTU/Crossformer}}
explicitly models cross-dimension interactions to enhance multivariate forecasting.

\noindent \textbf{Graph WaveNet}\cite{Wu2019GraphWF}\footnote{Code: \url{https://github.com/nnzhan/Graph-WaveNet}}
combines temporal convolutions with adaptive graph learning to capture inter-variable dependencies.

\noindent \textbf{MTGNN}\cite{Wu2020ConnectingTD}\footnote{Code: \url{https://github.com/nnzhan/MTGNN}}
learns a data-driven dependency graph and integrates it with temporal modeling blocks.

\noindent \textbf{StemGNN}\cite{DBLP:conf/nips/CaoWDZZHTXBTZ20}\footnote{Code: \url{https://github.com/microsoft/StemGNN}}
leverages spectral-temporal representations to model structured multivariate relations.

\noindent \textbf{CrossGNN}\cite{10.5555/3666122.3668153}\footnote{Code: \url{https://github.com/hqh0728/CrossGNN}}
refines representations via cross-variable graph reasoning to improve robustness.

\noindent \textbf{FourierGNN}\cite{DBLP:conf/nips/YiZFHHWACN23}\footnote{Code: \url{https://github.com/aikunyi/FourierGNN}}
performs graph learning in the frequency domain to capture periodicity-aware dependencies.

\textbf{(2) IMTS Models Adapted for Forecasting}

\noindent \textbf{GRU-D}\cite{cheRecurrentNeuralNetworks2018}\footnote{Code: \url{https://github.com/zhiyongc/GRU-D}}
incorporates learnable decay to account for irregular time gaps and missing observations.

\noindent \textbf{SeFT}\cite{Horn2019SetFF}\footnote{Code (SeFT/RainDrop): \url{https://github.com/mims-harvard/Raindrop}}
treats irregular observations as sets and applies permutation-invariant encoding for variable-length inputs.

\noindent \textbf{RainDrop}\cite{DBLP:conf/iclr/ZhangZTZ22}\footnote{Code: \url{https://github.com/mims-harvard/Raindrop}}
exploits inter-variable correlations with graph-based attention for irregular clinical series.

\noindent \textbf{Warpformer}\cite{Zhang2023WarpformerAM}\footnote{Code: \url{https://github.com/imJiawen/Warpformer}}
uses warping-based alignment with Transformer-style modeling to handle heterogeneous sampling patterns.

\noindent \textbf{mTAND}\cite{DBLP:conf/iclr/ShuklaM21}\footnote{Code: \url{https://github.com/reml-lab/mTAN}}
embeds continuous timestamps and aggregates irregular observations via time-attention mechanisms.

\textbf{(3) IMTS Forecasting Baselines}

\noindent \textbf{Latent-ODE}\cite{rubanova2019latent}\footnote{Code: \url{https://github.com/YuliaRubanova/latent_ode}}
evolves latent states in continuous time to enable forecasting from irregular observations.

\noindent \textbf{CRU}\cite{DBLP:conf/icml/SchirmerELR22}\footnote{Code: \url{https://github.com/boschresearch/Continuous-Recurrent-Units}}
combines continuous-time state evolution with principled irregular updates (filtering-style inference).

\noindent \textbf{Neural Flow}\cite{10.5555/3540261.3541892}\footnote{Code: \url{https://github.com/mbilos/neural-flows-experiments}}
parameterizes continuous-time dynamics with flow-based transformations for flexible latent trajectories.

\noindent \textbf{tPatchGNN}\cite{pmlr-v235-zhang24bw}\footnote{Code: \url{https://github.com/usail-hkust/t-PatchGNN}}
represents irregular sequences via patching and time-adaptive graph reasoning, serving as a strong recent baseline.

\noindent \textbf{TimeCHEAT}\cite{liu2025timecheat}\footnote{Code: \url{https://github.com/Alrash/TimeCHEAT}}
improves robustness under irregularity via patch-based modeling with channel-aware components.

\noindent \textbf{HyperIMTS}\cite{DBLP:conf/icml/LiL0ZL025}\footnote{Code: \url{https://github.com/Ladbaby/PyOmniTS}}
uses irregularity-aware message passing on a hypergraph to model temporal and variable dependencies.

\noindent \textbf{APN}\cite{Liu2025RethinkingIT}\footnotemark[\value{footnote}]
provides a competitive recent baseline emphasizing adaptive modeling under irregular observations.

\end{document}